\pdfoutput=1
\documentclass[11pt]{article}

\usepackage{acl}
\usepackage{times}
\usepackage{latexsym}
\usepackage[T1]{fontenc}
\usepackage[utf8]{inputenc}
\usepackage{microtype}
\usepackage{amsmath,amssymb}
\usepackage{booktabs}
\usepackage{array}
\usepackage{graphicx}
\usepackage{xcolor}
\usepackage{colortbl}
\usepackage{siunitx}
\usepackage{xurl}
\usepackage{enumitem}
\setlist{noitemsep}
\newcommand{\cls}[1]{\emph{#1}}
\definecolor{timesaved}{HTML}{2E9E44}
\definecolor{timelost}{HTML}{D7301F}

\newenvironment{chat}{\begin{quote}}{\end{quote}}

\newcommand{\quoted}[1]{\par\hspace*{1.5em}\textit{#1}\par}

\title{Reading the Chat Room: Classifying Intents within an
Irish Casual Football Community for Use in Automated Admin}
\author{Se\'an Healy\\
  \href{mailto:sean.healy@localteams.org}{\texttt{sean.healy@localteams.org}}
  \And James Weir\\
  \href{mailto:james.weir@localteams.org}{\texttt{james.weir@localteams.org}}}

\begin{document}
\maketitle

\begin{abstract}
Casual football is organised in WhatsApp groups, where admins
must read every reply to ascertain who is playing. We deploy a
system that interprets messages and records sign-ups and
withdrawals automatically, without asking players to install
an RSVP app or to follow prescriptive protocols. Hiberno-English complicates the NLP approach: replies
often lack a plain yes or no, and senders readily express
uncertainty or merely imply their RSVP. A hierarchical stack of
tree ensembles over linguistic and non-linguistic features, with
a fine-tuned 2B-parameter decision model as one input, reaches
0.855 macro F1 on seven-way
intent classification. At 95\% precision it fully automates
70\% of sign-ups
and 86\% of
withdrawals; less certain messages are clarified by a chatbot. We
argue that automation thresholds should be derived from time
saved rather than arbitrary precision targets, and we derive
this cutoff from two measurable durations. The system has served a
170-member group since 26~November~2026.
\end{abstract}

\section{Introduction}

Irish has no words for \emph{yes} and \emph{no}: a polar question is
answered by echoing its verb, so \emph{An mbeidh tú ann?} (``Will you
be there?'') is answered \emph{Beidh} (``[I] will
be'')~\citep{mccloskey1991clause,holmberg2016syntax}. Hiberno-English
kept the habit: ``Are you playing tonight?'' is as likely to get ``I
am'', ``I will, yeah'' or ``I would, if you're short'' as a bare
``yes''~\citep{filppula1999grammar,hickey2007irish,diamant2012responsive}.
Irish conversational style also avoids firm commitment: \emph{would}
hedges far beyond its conditional sense~\citep{farr2002would}, and
politeness is often a matter of what is left
unsaid~\citep{kallen2005politeness,barron2005offering}. A football
group chat fills with replies such as ``should be grand'' and ``can sub
if ye're stuck'', each of which an organiser must read and weigh before
booking a non-refundable pitch; waiting for tidier RSVPs risks losing
the slot to a competing group. We call this the \emph{race to
consensus}.

Recognising such replies is intent classification, a commercial staple
behind customer-service routing and booking
assistants~\citep{larson2019clinc,casanueva2020efficient}. Here the
intents are attendance decisions, and recognising them turns a chat
into a live sign-up list. Many products instead ask players to leave
the chat for a bespoke
app~\citep{goodrec,footyaddicts,fennessy2017kickabout},
and meet the classic barriers to groupware: every player must install
it while most of the benefit goes to the
organiser~\citep{grudin1988cscw,davis1989tam}, and it is useless until
most of the group has moved~\citep{katz1985network}. In a market
survey for a planned app, 74.3\% of 109 regular casual players said
they would download one, but only about half agreed to join its pilot,
and a few holdouts can thwart a game
(Appendix~\ref{app:background}). We build instead on what players
already use, language and the group chat
itself~\citep{klopfenstein2017rise}. Pre-trained encoders and small
language models can now be fine-tuned on a few hundred
conversations~\citep{liu2019roberta,loureiro2022timelms}, and open
bridges let a server read and post in an ordinary WhatsApp
group~\citep{matrixspec,mautrixwhatsapp}. Our contributions are:
\begin{itemize}
  \item a seven-intent task for attendance in group chats
    (Section~\ref{sec:problem});
  \item a deployed architecture in which classifications drive a
    revertible sign-up ledger, with tiers of automation and a
    clarifying chatbot (Sections~\ref{sec:design}
    and~\ref{sec:application});
  \item a hierarchical stacked classifier over linguistic and
    non-linguistic features, with a fine-tuned, quantised small
    language model as one feature block
    (Section~\ref{sec:method}), and an annotation tool built
    around the classifier's own errors (Appendix~\ref{app:annotation});
  \item a \emph{time-saved} criterion setting the automation
    threshold from two durations (Section~\ref{sec:time}).
\end{itemize}

\section{Related work}

Classifying utterances by their function is dialogue-act tagging,
where context has long been known to
matter~\citep{stolcke2000dialogue}; answers to polar questions are a
known source of
ambiguity~\citep{kramer2009polarity,holmberg2016syntax}.
Twitter-specific encoders are strong baselines for short informal
text~\citep{barbieri2020tweeteval,loureiro2022timelms}. Our classifier
is a stacked generalisation~\citep{wolpert1992stacked} over
out-of-fold inputs, avoiding a well-known source of
leakage~\citep{kaufman2012leakage}, with extremely randomised
trees~\citep{geurts2006extremely} calibrated by isotonic
regression~\citep{zadrozny2002transforming}. We fine-tune with
LoRA~\citep{hu2022lora} and compress by
quantisation~\citep{dettmers2022llmint8,dettmers2023qlora} and
vocabulary trimming~\citep{ushio2023trimming}. Deciding when to act
and when to defer is the reject option of \citet{chow1970optimum}, and
choosing the threshold from error costs is cost-sensitive
learning~\citep{elkan2001foundations}; Section~\ref{sec:time} applies
both to human time.

\section{Problem definition}
\label{sec:problem}

A \emph{conversation} is the window of a group chat from an
organiser's sign-up post to kick-off: one game, one conversation.
Every message in it is classified into one of seven intents, in a
hierarchy that the classifier mirrors (Table~\ref{tab:intents}).

\begin{table*}[t]
\centering
\caption{The intents: their group (the decision of the first model of
the stack, Section~\ref{sec:stack}), their definition, and their
number of messages $n$ in the annotated conversations (share in
brackets).}
\label{tab:intents}
\small
\begin{tabular}{>{\itshape}l l
  >{\raggedright\arraybackslash}p{0.54\textwidth} r}
\toprule
\multicolumn{1}{l}{Intent} & Group & Definition & $n$ \\
\midrule
Yes & \cls{RSVP} &
  The sender will play (``in'', ``I will, yeah'', ``should be
  grand''). &
  \num{473}
  (2.7\%) \\
Yes as sub & \cls{RSVP} &
  The sender offers to play only as a substitute or
  reserve: if someone drops out, if numbers are short, if needed
  (``can sub if stuck''). &
  \num{322}
  (1.8\%) \\
No & \cls{RSVP} &
  The sender will not play, or withdraws an earlier commitment
  (``have to pull out lads''). &
  \num{776}
  (4.4\%) \\
Uncertain & \cls{RSVP} &
  The sender might play but does not commit (``50/50,
  depends on work''). &
  \num{153}
  (0.9\%) \\
\midrule
Teams & \cls{Logistics or teams} &
  Picking or discussing teams. &
  \num{1109}
  (6.2\%) \\
Logistics & \cls{Logistics or teams} &
  Pitch, time, payment, equipment and other
  arrangements. &
  \num{5074}
  (28.6\%) \\
\midrule
Banter & \cls{Banter} &
  Everything else. &
  \num{9862}
  (55.5\%) \\
\midrule
\multicolumn{3}{l}{Total} &
  \num{17769} \\
\bottomrule
\end{tabular}
\end{table*}

Only \cls{Yes}, \cls{Yes as sub} and \cls{No} change who is playing,
and together they make up
8.8\% of messages. The other
intents are never acted on; we split them because one semantically
mixed non-RSVP class proved hard to learn, and the split lets admins
filter messages by importance.

\paragraph{A message alone is not enough.} ``Yes'' after the sign-up
post is a commitment; after ``Anyone got a spare ball?'' it is
logistics; and after ``Ciarán, are you out?'' it confirms that Ciarán
is out, so its intent is \cls{No}: a polar answer takes its meaning
from its question~\citep{kramer2009polarity}. ``Same'' means what its
predecessor means, and ``put me back in'' reverses an earlier
withdrawal. The classifier must therefore see the conversation so far,
including who wrote what and when.

\paragraph{Requirements.} An automatic change to the sign-up list is
seen by the whole group, so automation needs high precision
on the acted-on intents, and a calibrated confidence so that less
certain messages are handled differently, not ignored.

\section{System design}
\label{sec:design}

The group chat is bridged to a Matrix server, so the system reads the
chat as an ordinary member and can reply~\citep{mautrixwhatsapp}.
Each new message of an open conversation is sent, with the
conversation so far, to the classifier, which returns an intent and a
calibrated confidence. Each acted-on intent has three confidence
thresholds, chosen from out-of-fold precision-recall curves. At
\emph{full automation} (precision at least 95\%, close to the
time-saving optimum of Section~\ref{sec:time}) the sign-up, substitute
sign-up or cancellation is made at once; at \emph{automated follow-up}
(90\%) a chatbot asks the player to confirm; at \emph{admin
confirmation} (50\%) it asks an admin. Below that nothing happens.

\paragraph{A revertible ledger.} Every change comes from a
classification that may be wrong, so changes are recorded in an
append-only ledger: undoing a change adds a compensating entry, and
the attendance list is a function of the ledger, as in event
sourcing~\citep{fowler2005eventsourcing,helland2016immutability}.
Each entry records the message that caused it, the intent, the
confidence, the exact text classified and whether it was confirmed by
the player or an admin. A wrong change can thus be undone, disputed
placement (``I signed up first'') is settled by the order of entries,
and every reported error becomes training data.

\section{Data and annotation}
\label{sec:data}

The training data come from one group's WhatsApp chat export, split
into conversations at each sign-up post. An export maps imperfectly
onto the live chat: senders lack stable identifiers, media survive
only as placeholders and poll votes cannot be attributed
(Appendix~\ref{app:export}). Senders are linked to players in the
organiser's database by name rules and then by a fuzzy score
blending name similarity with how alike the sender's chat activity is
to the player's record (Appendix~\ref{app:linking}). The link
supplies features the chat cannot, such as a player's history,
reliability and age, and live they cost nothing.

Every message was annotated by one annotator in a purpose-built tool
that keeps the classifier in the loop
(Appendix~\ref{app:annotation}): it retrains as annotation proceeds,
its confident predictions can be accepted in bulk, and its errors form
a work list ordered by how confidently wrong they are, which catches
the annotation mistakes that bulk acceptance would otherwise carry
into training. A conversation enters the data set once kick-off has
passed: there are
\num{312} such conversations, with
\num{17769} messages.

\section{Methodology}
\label{sec:method}

\paragraph{Features.} Linguistic features come from the text of a
message and its predecessors; non-linguistic features from timing,
the sender and the conversation's other messages
(Table~\ref{tab:features}; details in Appendix~\ref{app:features}).
Previous-class features use annotated intents in training and
predicted ones live.

\begin{table*}[t]
\centering
\caption{Feature groups. Learned features (neighbours, language
models, previous classes in training) are computed out of fold over
whole conversations.}
\label{tab:features}
\small
\begin{tabular}{lp{12.5cm}}
\toprule
Group & Features \\
\midrule
\multicolumn{2}{l}{\emph{Linguistic}} \\
Surface & length in characters, lines, tokens, sentences and noun
  phrases; question mark; @-mention; emoji counts; word 1--3-grams \\
Grammar & tense flags (past, present, future, conditional); person of
  the first sentence's subject \\
Prototypes & per intent, maximum similarity of any sentence to
  curated example sentences \\
Neighbours & per intent, maximum and top-3 mean similarity of the
  message, its predecessor, and its first and last sentences to
  labelled messages of other conversations \\
RoBERTa & per stage, class probabilities from a Twitter-RoBERTa
  model over the sender's recent messages \\
Decider & seven class probabilities from a fine-tuned 2B decision
  model over the last eight messages \\
\midrule
\multicolumn{2}{l}{\emph{Non-linguistic}} \\
Timing & seconds to kick-off; weekday; weekend \\
Sender, here & earlier messages in this conversation (log); seconds
  since their previous one \\
Sender, chat & treasurer; first message ever; messages per day \\
Sender, RSVPs & earlier \cls{Yes}, \cls{Yes as sub} and \cls{No}
  (sigmoids and shares) \\
Sender, player & player linked; age; reliability, availability
  and fair play as of the message; flags for unknown values \\
Previous classes & intent of the previous message; mean and
  component-wise maximum over the last 3, 5 and 7 messages' intent
  probabilities and over the sender's own earlier messages \\
\bottomrule
\end{tabular}
\end{table*}

\paragraph{The hierarchical stack.}
\label{sec:stack}
Four ExtraTrees models (500 trees, balanced class weights) form a
chain that mirrors the intent hierarchy: A chooses the group; B1
separates \cls{Teams} from \cls{Logistics}; B2 separates a commitment
(\cls{Yes} or \cls{Yes as sub}), \cls{No} and \cls{Uncertain}; and C
separates \cls{Yes} from \cls{Yes as sub}. Each later model is trained
only on its group's messages and also receives the earlier models'
probabilities. Each intent is ranked by its probabilities along its
path, compared lexicographically, so A picks the group and the later
models the intent within it. An \emph{RSVP share rule} shows an
acted-on intent only when its probability within \cls{RSVP} exceeds a
threshold tuned within each fold's training data, and \cls{Uncertain}
otherwise. The shown intent's probability is calibrated with isotonic
regression on out-of-fold predictions, so a message's confidence
estimates the chance that its intent is right, which
Section~\ref{sec:time} relies on. Every learned input is out of fold
over one partition into whole conversations.

\paragraph{Language-model features.}
\label{sec:lms}
Four Twitter-RoBERTa
models~\citep{liu2019roberta,loureiro2022timelms}, one per stage,
classify a message from its \emph{sender cluster}: the message
preceded by the same sender's messages of the previous two minutes,
since many people write one thought as a quick succession of messages.
Strands Decider~2B~\citep{strandsdecider}, a decision model built on
Qwen3.5-2B-Base~\citep{qwen35}, answers a \emph{choice question}:
given a short description of the group, up to eight preceding messages
and the target message, which of the seven intents, with their
definitions, fits the target; a pointer head gives one probability per
option. We fine-tune it with LoRA, cross-fitted on the conversation
folds alongside a final model on all data, trained epoch-major so that
the out-of-fold features and the deployed model come from the same
epoch. We then quantise it to 4 bits and trim its vocabulary to the
5.3\% of tokens seen in training (Appendix~\ref{app:training}). A 2B
feature block, rather than a hosted LLM as the classifier, keeps every
message on the organiser's own hardware at no per-call cost; privacy
rules out hosted baselines.

\section{Evaluation}
\label{sec:evaluation}

All scores are out of fold under \texttt{GroupKFold} with
\num{3} folds over conversations, on
the same folds and messages, so every comparison is paired. Macro F1
is the headline metric, because the rare intents matter most.
Differences carry a 95\% interval and $P(\Delta>0)$ from a bootstrap
over whole conversations
(\num{2000}
resamples)~\citep{efron1993bootstrap}, and McNemar's exact
test~\citep{dietterich1998approximate}. Table~\ref{tab:ensemble} gives
each system's scores; the paired comparisons are in
Table~\ref{tab:paired} (Appendix~\ref{app:results}).

\begin{table*}[t]
\centering
\caption{Out-of-fold scores on the same messages and folds. Thr.: the
tuned RSVP share threshold (stacks only). Size: the pretrained and
fine-tuned models on disk, in GB, including the stacks' MiniLM
sentence encoder (0.09~GB) but not their trees (about 0.2~GB). t8, t4:
the trimmed 8-bit and 4-bit Decider. RoBERTa: the previous production
system and our baseline.}
\label{tab:ensemble}
\small
\setlength{\tabcolsep}{4pt}
\begin{tabular}{lrrrrrr}
\toprule
System & Macro F1 & Acc. & Macro P & Macro R & Thr. & Size \\
\midrule
Stack without language models & 0.492 & 0.777 & 0.500 & 0.507 & 0.35 & 0.09 \\
Stack with RoBERTa (baseline) & 0.842 & 0.930 & 0.828 & 0.857 & 0.34 & 2.09 \\
\midrule
Decider (trimmed 8-bit) alone & 0.829 & 0.914 & 0.838 & 0.822 & -- & 1.40 \\
Decider (trimmed 4-bit) alone & 0.833 & 0.915 & 0.845 & 0.822 & -- & 0.76 \\
Stack with Decider (t4), no RoBERTa & 0.814 & 0.913 & 0.808 & 0.821 & 0.32 & 0.85 \\
\midrule
Stack with RoBERTa + Decider (t8) & 0.855 & 0.934 & 0.841 & 0.869 & 0.26 & 3.49 \\
\textbf{Stack with RoBERTa + Decider (t4)} & \textbf{0.855} & \textbf{0.934} & \textbf{0.842} & \textbf{0.869} & \textbf{0.26} & \textbf{2.85} \\

\bottomrule
\end{tabular}
\end{table*}

\paragraph{F1.} Language models carry the task: the stack without
them reaches only 0.492 macro
F1, because the distinctions that matter are semantic and contextual.
The Decider alone, with no timing, sender or previous-class feature,
comes close to the RoBERTa stack
(0.833
against 0.842), and the
combination is best: adding the Decider block to the RoBERTa stack
gives 0.855
($P(\Delta>0) =
0.999$,
McNemar's
$p=0.003$),
with the gain in models A, B2 and C. RoBERTa remains necessary:
without it the stack scores
0.814, which we
attribute to its per-stage training. Compression costs nothing:
alone, the trimmed 4-bit Decider matches the full one
(Appendix~\ref{app:results}), and the
trimmed 4-bit and 8-bit Deciders are indistinguishable in the ensemble
(McNemar's
$p=0.87$),
so we deploy the 4-bit one, which needs about 1.8~GB of GPU memory and
scores a message in about 0.1~s. The deployed classifier reaches
0.934 accuracy; \cls{Uncertain} is
the hardest intent, mostly confused with the other RSVP intents
(Appendix~\ref{app:results}).

\paragraph{Recall at required precision.} The system acts on its own
only above a confidence threshold, so what matters in operation is the
recall of each acted-on intent at a required precision
(Table~\ref{tab:precision-gain}). At 95\% precision, recall of
\cls{Yes} goes from 0.58
to
0.70,
and of \cls{No} from 0.78
to
0.86.
A paired bootstrap over conversations, choosing each threshold afresh
in every resample, puts the gain in \cls{Yes} recall at
[0.03,
0.37]
and in \cls{No} recall at
[0.04,
0.15];
the \cls{Yes as sub} interval, from the fewest examples, includes zero.

\begin{table}[t]
\centering
\caption{Recall of the acted-on intents at a required precision, out
of fold: baseline (RoBERTa) / new system (RoBERTa + trimmed 4-bit
Decider).}
\label{tab:precision-gain}
\small\setlength{\tabcolsep}{4pt}
\begin{tabular}{lccc}
\toprule
Precision & \cls{Yes} & \cls{Yes as sub} & \cls{No} \\
\midrule
90\% & 0.75 / \textbf{0.80} & 0.57 / \textbf{0.78} & 0.86 / \textbf{0.91} \\
95\% & 0.58 / \textbf{0.70} & 0.37 / \textbf{0.52} & 0.78 / \textbf{0.86} \\
97\% & 0.34 / \textbf{0.65} & 0.34 / \textbf{0.37} & 0.65 / \textbf{0.80} \\
99\% & 0.29 / \textbf{0.47} & 0.04 / \textbf{0.32} & 0.44 / \textbf{0.72} \\

\bottomrule
\end{tabular}
\end{table}

\section{Time saved: choosing the automation threshold}
\label{sec:time}

At 99\% precision, automatic changes are rarely wrong, but
most RSVPs fail to reach the bar and are still handled manually. Lower
precision is worth accepting if correcting the extra errors
takes less time than the extra automation saves. We therefore choose
the threshold from two measured averages: $t_m$, the time to handle a
written RSVP by hand, and $t_c$, the time lost to noticing and undoing
an automatic change. For an acted-on intent $c$, let $N_c$ be the
number of messages whose true intent is $c$, and $R_c(\tau)$ and
$P_c(\tau)$ its recall and precision when messages shown as $c$ are
acted on at calibrated confidence $s \geq \tau$
(Table~\ref{tab:symbols} lists all symbols).

\paragraph{Expected saving.} Acting at $\tau$ makes $R_c N_c$ right
changes and $R_c N_c (1-P_c)/P_c$ wrong ones. Against handling every
message by hand, each right change saves $t_m$ and each wrong one
costs $t_c$; a wrong change to a message that is in fact another RSVP
still needs the same handling by hand as without automation. A missed
RSVP still costs $t_m$, but it is $t_m$ that automating it would have
saved: raising $\tau$ misses more RSVPs, and $R_c(\tau)$ charges each
one as $t_m$ not saved. Indeed the admin's total time is
$N_c t_m - S_c(\tau)$, where
\begin{equation}
  S_c(\tau)
  = N_c\,R_c(\tau)\left[t_m - t_c\,\frac{1-P_c(\tau)}{P_c(\tau)}\right].
  \label{eq:saving}
\end{equation}
Confusions among intents that are never acted on cost nothing.

\paragraph{The optimal threshold.} Because confidence is calibrated, a
message shown as $c$ with confidence $s$ is right with probability
$s$, and acting on it saves time on average exactly when
$s\,t_m > (1-s)\,t_c$. The saving is therefore largest
(Appendix~\ref{app:derivation}) at
\begin{equation}
  \tau^{*} = \frac{t_c}{t_m + t_c},
  \label{eq:threshold}
\end{equation}
the cost-based reject rule of \citet{chow1970optimum} and
\citet{elkan2001foundations} applied to human time. It depends only on
the ratio of the two times, not on the intent; the precision to
require of each intent is the one its curve gives at $\tau^{*}$. In
practice:
\begin{enumerate}
  \item log, for written RSVPs handled by hand, the time from opening
    each to completing it, and average to obtain $\hat t_m$;
  \item log, for wrong automatic changes, the time spent noticing
    and undoing each, and average to obtain $\hat t_c$;
  \item set $\hat\tau^{*} = \hat t_c / (\hat t_m + \hat t_c)$;
  \item for each intent, read the precision $P_c(\hat\tau^{*})$ off its
    out-of-fold curve and use it as that intent's required precision.
\end{enumerate}

\paragraph{Measured times.} At a desk, acting on an RSVP takes about a
minute and correcting a wrong change about two. That is rarely the
situation: players often withdraw while the admin is driving to the
game, and changes are often entered only after it. In our group, the
median delay from a written RSVP to its manual action was 17 minutes,
and from a wrong change to its correction 26. Switching tasks and
resuming interrupted work carry costs of their own beyond the action
itself~\citep{monsell2003task,mark2005fragmented,leroy2009attention},
so we take the observed delays as the times
(Appendix~\ref{app:times}):
$t_m = \num{1020}$~s and
$t_c = \num{1560}$~s, so
$\tau^{*} = 0.605$ (the
at-desk times would give 0.667). Acting on every message above it
gives a precision of
95.0\%,
92.5\% and
95.0\% for \cls{Yes},
\cls{Yes as sub} and \cls{No}, with recalls of
0.72,
0.69 and
0.86. Over the annotated
conversations, handling every RSVP by hand would take
445~h; acting
at $\tau^{*}$ saves
348~h and costs
31~h of
corrections, a net saving of
317~h
(Appendix~\ref{app:automation} accounts for every message).
Table~\ref{tab:saving} applies Equation~\eqref{eq:saving} at four
required precisions: as calibration is imperfect, a lower bar can save
more for some intents, but none saves more in total than $\tau^{*}$.

\begin{table}[t]
\centering
\caption{Time saved per true RSVP message, in seconds, from
Equation~\eqref{eq:saving} at each required precision. Bold: the
largest per intent.}
\label{tab:saving}
\small\setlength{\tabcolsep}{4pt}
\begin{tabular}{lccc}
\toprule
Precision & \cls{Yes} & \cls{Yes as sub} & \cls{No} \\
\midrule
90\% & \textbf{678.7} & \textbf{664.3} & 775.2 \\
95\% & 656.7 & 496.5 & \textbf{806.3} \\
97\% & 630.1 & 365.6 & 780.8 \\
99\% & 469.9 & 321.5 & 727.3 \\

\bottomrule
\end{tabular}
\end{table}

\section{Application}
\label{sec:application}

Live, each new message is scored with the stack. Above the
full-automation threshold, \cls{Yes} appends a sign-up, \cls{Yes as
sub} a substitute sign-up and \cls{No} a cancellation, unless the game
has closed or the change would have no effect. The player is told
privately, with a link to undo the change, which appends a
compensating entry. In the follow-up tiers, a chatbot writes to the
player directly, from fixed templates:
\begin{chat}
Hi Ciarán, you wrote in [group]:
\quoted{Yeah should be grand}
Can you confirm if you will be playing or not?\\
(automated message)
\end{chat}
The reply is classified in place of the original message, in its
conversation, so ``yep'' is read in context. An RSVP makes the ledger
entry; anything else is handed to an admin. In the lowest tier the
chatbot asks an admin, whose third-person answer (``he is, yeah'') a
small local language model rewrites in the first person before it is
classified (Appendix~\ref{app:application}).

\paragraph{Clarifications in practice.} Each person has at most one
open clarification at a time, closed without effect by a newer
RSVP or the game closing, so a late answer never overwrites a
later decision.

\paragraph{Deployment.} The system has been live since
26~November~2026 in the Dublin group chat whose export provided the
training data (170 members). The group sees a median of
213 messages a week, of which a median of 31 are RSVPs, scattered
through the conversation among \cls{Banter}, \cls{Logistics}
and \cls{Teams} messages.

\section{Lessons learned}
\label{sec:lessons}

\paragraph{Annotation or model errors?} Many of the
classifier's apparent errors were annotation related. Bulk acceptance
of confident predictions saves time but feeds the classifier's own
mistakes back into training; a work list of the most confidently wrong
labels balances automation and rigour.

\paragraph{The label set is found, not given.} Intents that seemed
distinct at first proved hard to separate, and were
merged (an early \cls{Cancel} into \cls{No}).

\paragraph{Exports are not the live chat.} The chat export lacks
stable sender identifiers, attributable poll votes and media types
that match what the live bridge delivers. Training data from an
export must be reconciled with the live feed, or features differ
between training and deployment.

\paragraph{Precision targets are arbitrary.} A fixed bar, such as the
97\% we began with, leaves many correct RSVPs to be handled by hand;
the time-saved threshold replaces it, though times measured in one
group may not suit another.

\paragraph{Reading the chat is an on-ramp.} Once the feature was
announced, about half of the group went back to RSVPing in writing,
and the rest kept using the sign-up link. Reading the chat removes the
onboarding barrier while players settle into the standard route, so
we suggest keeping a low-cost sign-up page and letting the classifier
catch the changes that bypass it.

\paragraph{One group, one annotator.} The data come from a single
Dublin group, annotated by one person who knows its members and its
idiom. Applying the annotation tool to further groups, in Ireland and
elsewhere, would test how well the classifier transfers between groups
and dialects, measure agreement between annotators, and tighten the
intervals on gains that are in places suggestive rather than
conclusive. Further lessons and future work are in
Appendix~\ref{app:lessons}.

\section{Conclusion}

In Ireland, casual football is often organised in group chats, in a
dialect with no fixed `yes' or `no' and a culture of provisional
plans. Rather than ask players to move to an app, we automate around
the way they already work. A hierarchical stack of linguistic and
non-linguistic features, with a fine-tuned and compressed
2B-parameter decision model as one feature block, reaches
0.855 macro F1, and at 95\%
precision automates
86\% of withdrawals
and 70\% of
sign-ups, with changes recorded in a revertible ledger and uncertain
messages clarified by a chatbot. We propose that the point of full
automation be set by the time it saves people, and show that a
calibrated classifier turns that into a simple rule: automate every
message whose confidence exceeds $t_c/(t_m+t_c)$.

\section*{Ethical considerations}

The training data are messages from a private group chat. Consent
was sought via group and direct WhatsApp messages to each individual
who had sent at least one message in the group. The messages of those
who declined or did not reply were removed from the data set;
they were few enough not to affect conversation structure and
flow. The chat export is stored on a secure machine and has not
been transmitted over a network since it was first downloaded
from WhatsApp. Only the annotator has access to it, and it will
not be released. No names of members, the group, its contact
number or the deployed service appear in this paper. Only aggregate
answers to the market survey of Appendix~\ref{app:background} are
reported. The deployment was announced to the group, and each player
can undo any automatic change to their own sign-up.

\bibliography{refs}

\appendix

\section{Sign-up apps and the cost of onboarding}
\label{app:background}

\paragraph{The current landscape.} Many products have tried to
organise casual sport via bespoke apps. Some remain active: GoodRec runs pickup
games across US cities~\citep{goodrec}.  Athletizer~\citep{athletizer} and
GruMatch~\citep{grumatch} connect players to games. Footy Addicts has run pickup
football in England since 2013~\citep{footyaddicts}.  Others did not last or
never launched. Kickabout, announced in 2017 for Ireland and Britain, was
started because its founders ``couldn't book a pitch through WhatsApp and ensure
enough players''~\citep{fennessy2017kickabout}. The Irish app Match
Hero~\citep{matchhero} has since gone
quiet, and another app planned a 2025 pilot for Dublin's five-a-side
players, built on private leagues, payment tracking and automatic
substitutes. Every one of these products asks players to leave the
group chat for a bespoke app.

\paragraph{The cost of onboarding.} Moving a group to a new app is
hard. Each player must install it, register and keep using it, and
much of the benefit (an accurate list, collected payments, balanced
teams) goes to the organiser. Grudin identified this disparity between
who does the work and who benefits as the first reason that groupware
fails~\citep{grudin1988cscw}. Adoption also depends on perceived
usefulness to the user~\citep{davis1989tam}. A sign-up app has
strong network effects: it is useless until most of the group has
moved~\citep{katz1985network}. Some players also choose to keep their
technological footprint small; an app they
must install excludes them, thus shrinking the pool.

\paragraph{Willingness is not adoption.} The planned Dublin app's
market survey asked 109 regular casual players whether they would
download a five-a-side app to help organise and streamline games and
make them more fun: 74.3\% said yes, 21.1\% maybe and 4.6\% no. Yet
only 54 respondents, about half, agreed to join the app's pilot: a
reluctance to install that the 74.3\% hides. That figure thus
indicates the addressable market, not uptake: a five-a-side game
needs ten players, and losing a few who refuse the app can thwart it.
The sample is also biased towards regular players, while a long tail
of players play only occasionally. And willingness to install an app
is not willingness to keep using it: a new app has early bugs, and its
users are only those who went to the trouble of installing it and
registering their personal details, which lays bare the missing
network effect.

\section{From a chat export to conversations}
\label{app:export}

An export is a text file with one line per message (``[date, time]
sender: text''), and it maps imperfectly onto the chat it records:
\begin{description}
  \item[Senders.] A sender appears under the name the exporting phone
    has saved for them, or, when it has none, as a phone number,
    sometimes with the name the sender chose for themselves. The phone
    number, the one stable identifier, is missing for every saved
    contact, and the same person can appear under different names over
    the years.
  \item[Media.] Photos, GIFs, videos, stickers and voice notes appear
    only as placeholders (``image omitted'', ``GIF omitted''), and
    their categories do not line up with what the live bridge
    delivers: a GIF, for instance, travels as a short looping video.
    Over two thousand messages of the export are such placeholders.
  \item[Polls.] A poll appears with its options and vote counts
    (``Yes (13 votes)''), but not who voted. A vote is itself an RSVP,
    yet in the export it cannot be attributed to anyone.
  \item[Edits and deletions.] Edited messages keep only their final
    text with an edit marker, and deleted messages leave only a
    marker.
\end{description}

\section{Linking senders to players}
\label{app:linking}

Senders are linked to players in two steps.

First off, senders are matched to players with the most to the least frequent
game signups. Next we try exact full name matching; then, for a short name
sender, we use exact first name, exact surname, nickname in brackets.  Each
matched player is removed from consideration for less frequent senders, and when
several players qualify, the one with more registrations is mapped.

Lastly, remaining unmatched senders are matched by a fuzzy score, blending how
alike the names are with how alike their activity is. Let $x$ be the names' text
similarity (one minus the length-normalised Damerau--Levenshtein distance) and
$d$ the similarity of the sender's percentile rank by message count to the
player's percentile rank by game registrations. The score is:
\begin{equation}
  \mathit{score} = x^2 + (1 - x)\,d.
  \label{eq:match}
\end{equation}

The less alike the names are, the more the distributions
decide. A match needs a score of at least 0.7 and a text similarity of
at least 0.6. For example, a sender shown as ``Ger'' is as close in
spelling to a player Gerard Nolan as to a player Gerry Walsh; if
``Ger'' is among the chat's most active senders and Gerard plays most
weeks while Gerry has played twice, the distributions choose Gerard
as the mapped internal player.

The distribution term assumes that people who write a lot also play a lot. That
is not always so: some chatty members rarely play, and some regulars hardly
write. In our group, these cases were rare and made no material difference to
player mapping, because the name terms decided almost every one.
Failures usually involved once-off players (of little consequence).

\section{The annotation tool}
\label{app:annotation}

\begin{figure*}[t]
  \centering
  \fbox{\includegraphics[width=\dimexpr\textwidth-2\fboxsep-2\fboxrule]{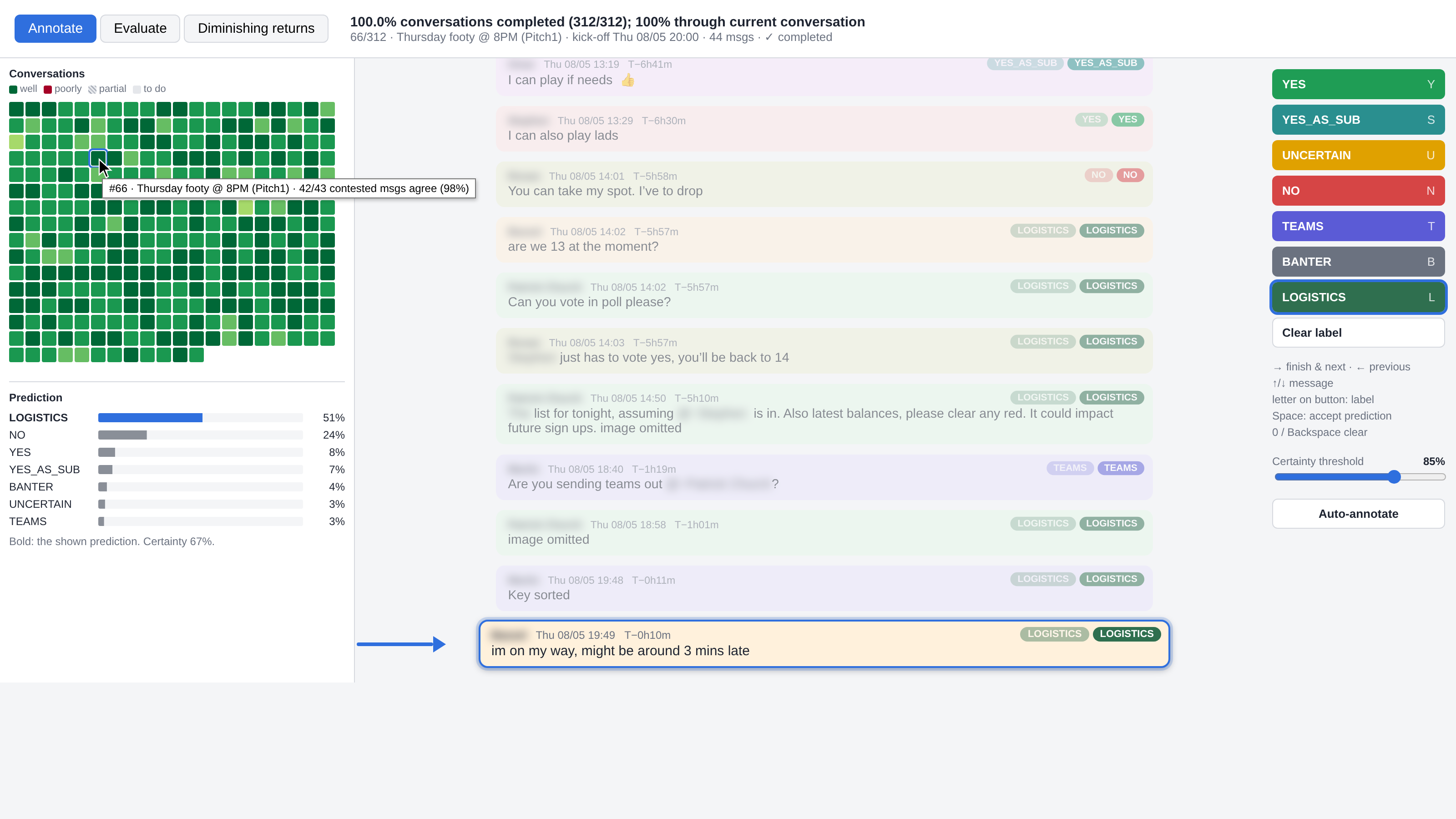}}
  \caption{The annotation tool. Left: the conversation grid, coloured
    by agreement between annotation and prediction, with a
    conversation's summary on hover, and the selected message's
    predicted probabilities. Centre: the conversation in chat order,
    each message with its annotated and predicted intent; messages
    the classifier is sure of are faded. Right: the intent keys, the
    certainty dial and \emph{Auto-annotate}. Names are
    blurred.}
  \label{fig:annotator}
\end{figure*}

Every message was annotated by one annotator in a
purpose-built web tool (Figure~\ref{fig:annotator}). Its design
applies to WhatsApp chat annotation
generally.
\begin{itemize}
  \item \textbf{Conversations as the unit.} A sidebar interactive
    tile plot shows every conversation, coloured by how well the current
    classifier performs on it, by whether it is partly annotated, or as still to
    do.  A conversation is shown whole, in chat order, so each message is
    labelled in its surrounding context.
  \item \textbf{Keyboard labelling.} Each intent has a hotkey, and arrow
    keys move between messages, so a conversation of a hundred
    messages is labelled in a few minutes.
  \item \textbf{The classifier in the loop.} Each message carries the
    classifier's predicted intent and confidence, with a marker where
    it disagrees with the annotation. A certainty dial fades the
    messages the classifier is sure of, so attention goes where the
    classifier is unsure. The exact context the classifier sees for a
    message can be opened beside it.
  \item \textbf{Auto-annotate.} One button labels every unlabelled
    message in the conversation that the classifier predicts above the
    dial's confidence with its predicted intent, so a conversation of
    routine banter and logistics needs only its harder messages
    labelled by hand.
  \item \textbf{Retraining as you go.} Completing or re-annotating a
    conversation retrains the classifier in the background, so its
    predictions and scores follow the annotation.
  \item \textbf{Errors as a work list.} The evaluation view shows each
    model's report and confusion matrix. Clicking a cell opens exactly
    the messages in it, one after another, with the likeliest
    annotation mistakes first (those whose annotated intent the classifier
    finds least probable). Many errors turned out to be
    annotation mistakes and were corrected this way.
  \item \textbf{Diminishing returns.} The classifier is also retrained
    on growing prefixes of the conversations, and the resulting
    learning curve shows whether annotating more conversations still
    pays.
\end{itemize}

\begin{figure*}[t]
  \centering
  \fbox{\includegraphics[width=\dimexpr\textwidth-2\fboxsep-2\fboxrule]{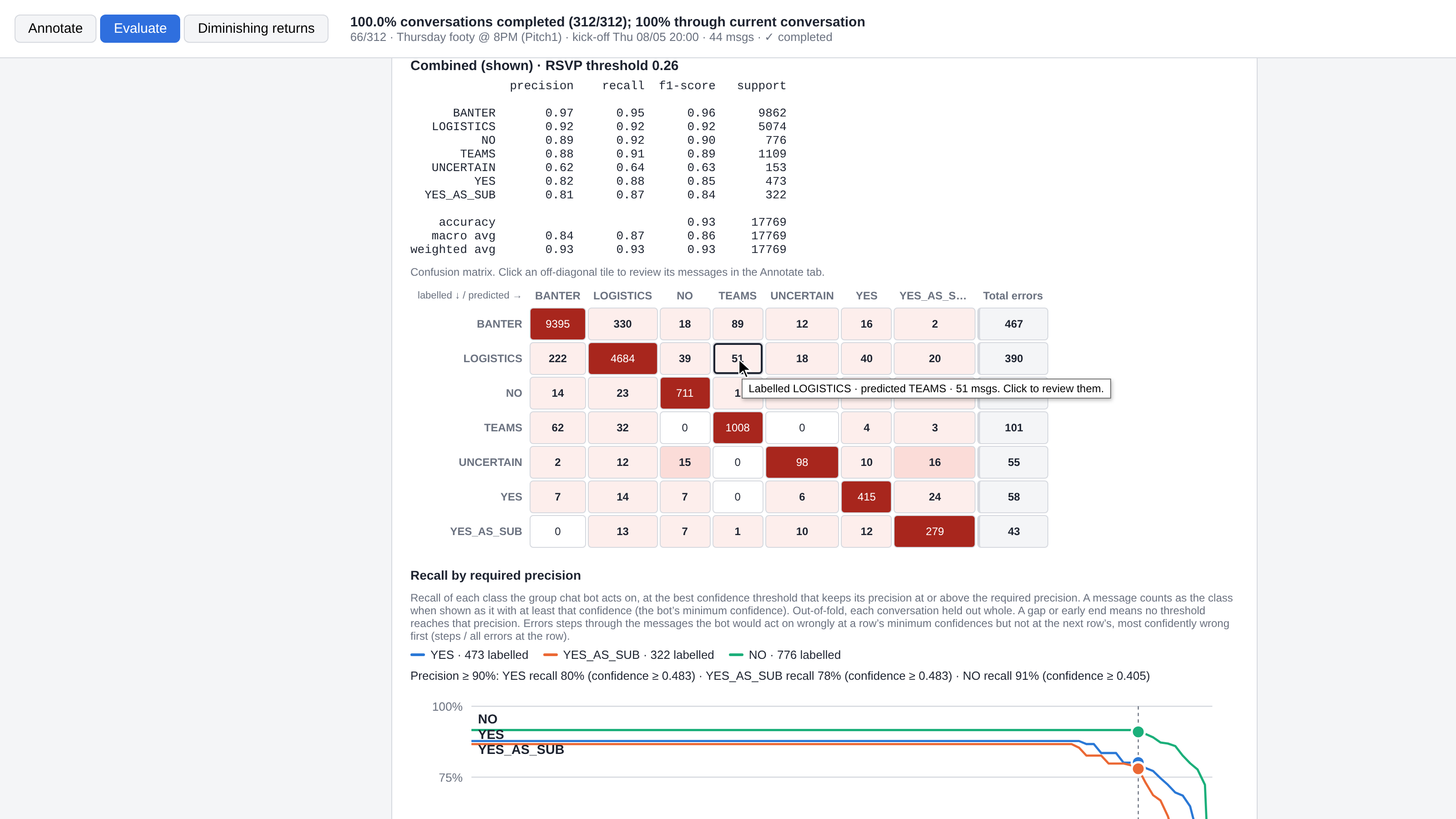}}
  \caption{The evaluation view: the combined classifier's report and
    confusion matrix. Each off-diagonal tile is a link to its
    messages; here, the messages annotated \cls{Logistics} but
    predicted \cls{Teams}.}
  \label{fig:confusion-tool}
\end{figure*}

Auto-annotate makes the error work list essential rather than a
convenience. Labels accepted in bulk carry the classifier's own
mistakes into the annotation, where they would otherwise be scored as
correct and learnt again at the next retraining. Because every cell
of the confusion matrix opens its messages (Figure~\ref{fig:confusion-tool}),
a cell that grows after bulk annotation can be traced to the
messages behind it and put right in a few keystrokes, and the most
confidently wrong predictions, those auto-annotation would accept
first, come to the top of the list. Bulk annotation and the error
work list are thus two halves of one loop: the first spends little
effort where the classifier is right, and the second finds where it
was not.

The set of intents was itself refined during annotation: classes
that proved hard to separate were merged into their successors (for
example, an early \cls{Cancel} class into \cls{No}), and the tool
applies such merges to every earlier annotation.

\section{Feature details}
\label{app:features}

\subsection{Linguistic features}

\paragraph{Surface form.}
We count a message's characters, lines,
tokens, sentences and noun phrases (identified via spaCy). Two
flags record a question mark and an @-mention (usually a reply to
a particular person). Two sparse blocks hold the counts of word
1-, 2- and 3-grams within sentences (at most \num{5000}, each in
at least two messages) and of each emoji.

\paragraph{Grammar.} A transformer dependency parser (spaCy) supplies
tense and person, with intention of separating commitments (``I'll play'', ``I'm
in'') from reports (``he played''), conditionals (``I could if
needed'') and questions about others. Four flags mark whether any
verb in the message is in the past (a past-tense verb, or a
participle with auxiliary \emph{have}), the present, the future
(\emph{will}, \emph{shall}, contracted \emph{'ll}, or \emph{going
to}/\emph{gonna} with a bare verb), or the conditional
(\emph{would}, \emph{could}, \emph{should}, \emph{might},
contracted \emph{'d}). Three further flags give the grammatical
person of the subject of the first sentence. Given the
hedging use of \emph{would} in
Hiberno-English~\citep{farr2002would}, the conditional flag may
be a weak signal by design.

\paragraph{Prototype sentences.} For each intent we curated between 8
and 50 typical sentences (``Put me down as a sub'', ``I'll confirm
later'', ``Has someone booked the pitch?''). Each sentence of a
message is embedded with a MiniLM sentence
encoder~\citep{reimers2019sbert,wang2020minilm}. The feature for an
intent is the maximum cosine similarity between any sentence of the
message and any of that intent's prototypes.

\paragraph{Labelled neighbours.} Four texts per message are embedded
with the same encoder: the message, its predecessor in the
conversation, and its first and last sentences. Each is compared with
the corresponding texts of labelled training messages. For each
intent, the maximum similarity and the mean of the top three
similarities become features. Pairs from the same conversation are
excluded, so a training row sees only other conversations, exactly as
a held-out row does.

\paragraph{Context language models.} Two kinds of fine-tuned language
model read a message in its context and contribute their class
probabilities as features (Section~\ref{sec:lms}). Both are
linguistic features, though learned rather than hand-built.

\subsection{Non-linguistic features}
\label{sec:nonling}

\paragraph{Timing.} The seconds remaining to kick-off, the weekday,
and a weekend flag. Commitments cluster after the sign-up post and
withdrawals close to kick-off.

\paragraph{The sender in this conversation.} The logarithm of the
number of messages the sender has already written since the sign-up
post, and the seconds since their previous one (a default of two days
if none). A first reply could be more likely an RSVP than a tenth.

\paragraph{The sender in the whole chat.} Whether the sender is the
group's treasurer; whether this is the sender's first message ever in
the chat; and the sender's messages per day since their first.
Newcomers tend to ask logistics questions, and the treasurer's
messages are often regarding payment.

\paragraph{The sender's RSVP history.} Counts of the sender's earlier
messages, across all conversations and strictly before this one,
labelled \cls{Yes}, \cls{Yes as sub} and \cls{No}. Each count enters
as a sigmoid and as a share of the three sigmoids. Some players
habitually offer to sub; others often withdraw late.

\paragraph{The sender as a player.} Linking senders to players
(Section~\ref{sec:data}) adds features from the organiser's
database: age, reliability,
availability and organisational involvement scores from the
group's leaderboard. Each score is computed only from data
submitted before the message was sent, so that no feature {\it sees
the future}. Live, the deployed service computes the same values
from its records and sends them with each message. The database
begins in August~2025, so earlier messages have no scores, and an
age is known for about two-thirds of messages; flags mark the
unknown values.

\paragraph{Previous classes.} The intent of the preceding message,
one-hot; the mean and component-wise max over the intent
probability distributions for the previous 3, 5
and 7 messages; and the same for the sender's own
earlier messages in the conversation.  Some message classes often
come in quick succession, e.g. messages regarding \cls{Teams}.
Additionally, a message that might otherwise look logistical,
when surrounded by lots of \cls{Banter} messages, may well be
tongue-in-cheek banter.
For these {\it message intent sequences},
training uses annotated intents;
live, predicted intents are all that is available.  An assumption
is made here: predicted intents model ground-truth
intents reasonably well.

\section{The stack and language models in detail}
\label{app:training}

\paragraph{Combination.} Each intent is ranked by the tuple of its
probabilities along its path (e.g.\ \cls{No} by
$(P_A(\cls{RSVP}), P_{B2}(\cls{No}))$), compared lexicographically, so
A picks the group and the later models the intent within it.
This means that heavier models can often in practice be avoided,
e.g. if \cls{Banter} is identified as the class right away by
model A.  An \emph{RSVP share rule} shows \cls{Yes}, `\cls{Yes as
sub}' or \cls{No} only when its probability within \cls{RSVP}
exceeds a threshold, and \cls{Uncertain} otherwise; the threshold
is tuned for macro F1 within each fold's training data. The shown
intent's probability is then calibrated with isotonic regression
fitted on out-of-fold
predictions~\citep{zadrozny2002transforming}. As a result, the
confidence of a message estimates the probability that its intent
is correct, which Section~\ref{sec:time} relies on.

\paragraph{Leakage control.} Every learned input is out of fold over
the same partition into whole conversations. Each stage is trained on
the earlier stages' out-of-fold outputs; neighbour features exclude
the message's own conversation; and the language-model features are
probabilities from models that never saw the message's conversation.

\paragraph{Twitter-RoBERTa.} Four RoBERTa-base
models~\citep{liu2019roberta},
\texttt{twitter-roberta-\allowbreak{}base-2022-154m}
\citep{loureiro2022timelms}, are trained, one per stage, each
with that stage's classes and scope. Each classifies a message
from its \emph{sender cluster}: the message preceded by the same
sender's messages of the previous two minutes (at most five), as
``time, sender, text'' lines, with the target below a delimiter.
This reflects the {\it quick succession} messaging style
adopted by some in their instant messaging dialog.  Such a series
of messages, we argue, comprises a single unit of communication,
and we refer to these as a message cluster. Model A's input also
includes the immediately preceding message from anyone other than
the sender of the message cluster. Each of the four models is
cross-fitted on the conversation folds (training details below).

\paragraph{A recent model.} Strands Decider~2B~\citep{strandsdecider}
is a decision model built on Qwen3.5-2B-Base~\citep{qwen35}. It
answers a \emph{choice question}: a state, instructions and a set
of named options with definitions, rendered into one prompt. A
pointer head scores the options' positions in the prompt, and a
softmax over them gives one probability per option. Our state is
a short preamble describing the group, up to eight preceding
messages of the conversation (from anyone) as ``time, sender,
text'' lines, and the target message below a delimiter. The
question asks which intent fits the target, using the lines above
only as context, and offers the seven intents with the
definitions of Section~\ref{sec:problem}. The Decider sees no
timing, sender-history, etc., only text. We fine-tune it with
LoRA adapters~\citep{hu2022lora} and class-weighted cross-entropy
over the options, with option order shuffled per example
(details below).

\paragraph{Cross-fitting, epoch-major.} The stack needs out-of-fold
Decider probabilities, and deployment needs one model trained on all
data. We train four jobs side by side: one per conversation fold
(trained on the other two folds) and a final job on all
conversations. Training is \emph{epoch-major}: epoch~1 of each job,
then epoch~2 of each, and so on.  This provides useful
{\it midway} evaluation, when the last epoch hasn't been reached
yet.  After each epoch the three fold
jobs' held-out probabilities give a pooled out-of-fold macro F1. If it
improves on every earlier epoch, all four jobs' models from that
epoch are saved together. The final model, which has no held-out data
of its own, is thereby selected by the cross-validation of the same
recipe, and the out-of-fold features and the deployed model always
come from the same epoch.

\paragraph{Compression.} Using a 2B model as one feature block,
rather than a large hosted LLM as the classifier, is a deliberate cost
and latency choice: every message of a busy chat is scored, on the
organiser's own hardware, with no per-call fee and no message leaving
the server. Smaller models are cheaper to serve and run
on more modest hardware. After training we merge the adapters and
quantise the model to 8 bits~\citep{dettmers2022llmint8}
and 4 bits~\citep{dettmers2023qlora}. We then trim the
vocabulary~\citep{ushio2023trimming}: the embedding table keeps only
the tokens that occur in the training prompts, plus the special
tokens and all byte-level tokens, so any unseen text still encodes.
Of \num{248077} tokens, \num{13173} are kept (5.3\%). Each fold's
compressed model is scored on its own held-out messages, so every
variant has out-of-fold probabilities and can feed the stack.

\paragraph{Training the RoBERTa models.} Each is fine-tuned for six epochs (AdamW, learning rate
$3\times10^{-5}$, batch 8, balanced class weights capped at 10, frozen
word embeddings) and cross-fitted on the conversation folds.

\paragraph{Training the Decider.} We fine-tune it with LoRA adapters (rank 48, $\alpha=96$, dropout
0.05) on all attention, MLP and linear-attention projections, with
class-weighted cross-entropy over the options and option order
shuffled per example (AdamW at $10^{-4}$, 5\% warm-up, linear decay,
gradient accumulation over 8 examples).\footnote{Training used one
NVIDIA RTX~5060 with 8~GB of memory and gradient checkpointing (about
6.5~GB at peak). One epoch of the four cross-fitted jobs took about
10~hours.}

\section{Further results}
\label{app:results}

Table~\ref{tab:paired} gives the paired comparisons of
Section~\ref{sec:evaluation}, Table~\ref{tab:per-class} the deployed
classifier's scores per intent, and Table~\ref{tab:precision} its
recall at each required precision with the confidence threshold that
achieves it. Table~\ref{tab:system-stages} gives each stack model's
macro F1 per system; Table~\ref{tab:epochs} the Decider's training curve;
Table~\ref{tab:compression} the compressed Decider variants; and
Tables~\ref{tab:stages}, \ref{tab:confusion}
and~\ref{tab:confusion-stages} the deployed classifier per model and
its confusion matrices.

\paragraph{Language models carry the task.} The classical stack,
with every hand-built feature, reaches only
0.492 macro F1, and its B2
model, which separates commitments from withdrawals and hedges,
scores 0.388
(Table~\ref{tab:system-stages}). The distinctions that matter are
semantic and contextual, as Section~\ref{sec:problem} argued, and
counting, parsing and similarity do not capture them.

\paragraph{The Decider alone comes close to the stack.} Without any
timing, sender, neighbour or previous-class feature, the fine-tuned
Decider reaches
0.833 macro
F1, against 0.842 for the
RoBERTa stack, which has all of the aforementioned.

\paragraph{The combination is best.} Adding the Decider block to the
RoBERTa stack gives
0.855
macro F1. The bootstrap puts
100\%
of its mass above zero, and McNemar's test gives
$p=0.003$.
Per stage (Table~\ref{tab:system-stages}), the gain lies in models
A, B2 and C: the group decision, the sign-up decision and the choice
between a place and a substitute's place. RoBERTa
remains necessary: the stack with the Decider but without RoBERTa
scores 0.814. We
attribute this to the RoBERTa models being trained for each stage's
own classes and scope, whereas the Decider offers one flat seven-way
vector.  Future work may take a similar 4-model train approach
with decider, but this does raise the barrier of entry, as
fine-tuning a Strands Decider (2B) model can take days.

\paragraph{Training / compression.} The Decider's pooled
out-of-fold macro F1 rises steadily over five epochs, and two further
epochs at a lower learning rate do not improve it
(Table~\ref{tab:epochs}). Compression costs the Decider nothing on its own
(Table~\ref{tab:compression}): 8-bit quantisation changes 0.6\% of
predictions and leaves macro F1 unchanged, 4-bit quantisation changes
1.4\% and raises it slightly, and vocabulary trimming is exactly
lossless. Inside the ensemble, the trimmed 4-bit Decider gives
0.855
macro F1 against
0.855 for
the trimmed 8-bit one, a difference indistinguishable from zero
(McNemar's
$p=0.87$;
Table~\ref{tab:paired}). We therefore deploy the trimmed 4-bit model,
which needs about three quarters of the trimmed 8-bit model's GPU
memory and half its disk space.\footnote{On the training GPU, the
trimmed 4-bit Decider needs about 1.8~GB of memory (the trimmed 8-bit
one 2.4~GB, the full bf16 model about 5.2~GB) and scores a message in
about 0.1~s.}

\begin{table*}[t]
\centering
\caption{Paired comparisons of macro F1. $\Delta$: first minus second;
interval and $P(\Delta>0)$ from a bootstrap over conversations;
$n_{1}/n_{2}$: messages only the first / only the second gets right;
$p$: McNemar's exact test. R: RoBERTa; D: Decider.}
\label{tab:paired}
\small
\setlength{\tabcolsep}{4pt}
\begin{tabular}{llrcrrr}
\toprule
System & Against & $\Delta$ & 95\% interval & $P(\Delta>0)$
  & $n_1/n_2$ & $p$ \\
\midrule
R + D (t4) & RoBERTa & $+0.013$ & $[+0.005, +0.022]$ & 1.00 & 313/241 & 0.00 \\
R + D (t8) & RoBERTa & $+0.013$ & $[+0.004, +0.021]$ & 1.00 & 303/228 & 0.00 \\
R + D (t8) & R + D (t4) & $-0.001$ & $[-0.005, +0.004]$ & 0.38 & 82/79 & 0.87 \\
R + D (t4) & D (t4), no R & $+0.041$ & $[+0.027, +0.056]$ & 1.00 & 709/334 & $<10^{-30}$ \\
D (t4) alone & RoBERTa & $-0.009$ & $[-0.027, +0.008]$ & 0.14 & 633/896 & $<10^{-10}$ \\
D (t4), no R & RoBERTa & $-0.028$ & $[-0.045, -0.011]$ & 0.00 & 528/831 & $<10^{-15}$ \\
Classical & RoBERTa & $-0.350$ & $[-0.370, -0.330]$ & 0.00 & 446/3153 & $<10^{-300}$ \\

\bottomrule
\end{tabular}
\end{table*}

\begin{table}[t]
\centering
\caption{The deployed classifier per intent, out of fold.}
\label{tab:per-class}
\small\setlength{\tabcolsep}{4pt}
\begin{tabular}{lrrrr}
\toprule
Intent & Precision & Recall & F1 & Messages \\
\midrule
\cls{Yes} & 0.819 & 0.877 & 0.847 & \num{473} \\
\cls{Yes as sub} & 0.806 & 0.866 & 0.835 & \num{322} \\
\cls{No} & 0.892 & 0.916 & 0.904 & \num{776} \\
\cls{Uncertain} & 0.616 & 0.641 & 0.628 & \num{153} \\
\cls{Teams} & 0.877 & 0.909 & 0.892 & \num{1109} \\
\cls{Logistics} & 0.917 & 0.923 & 0.920 & \num{5074} \\
\cls{Banter} & 0.968 & 0.953 & 0.960 & \num{9862} \\

\bottomrule
\end{tabular}
\end{table}

\begin{table*}[t]
\centering
\caption{The deployed classifier's recall of each acted-on intent at
the best confidence threshold meeting a required precision, and that
threshold (calibrated confidence), out of fold.}
\label{tab:precision}
\small
\begin{tabular}{lrrrrrr}
\toprule
 & \multicolumn{2}{c}{\cls{Yes}} & \multicolumn{2}{c}{\cls{Yes as sub}}
  & \multicolumn{2}{c}{\cls{No}} \\
\cmidrule(lr){2-3}\cmidrule(lr){4-5}\cmidrule(lr){6-7}
Required precision & Recall & Thr. & Recall & Thr. & Recall & Thr. \\
\midrule
90\% & 0.80 & 0.48 & 0.78 & 0.48 & 0.91 & 0.41 \\
95\% & 0.70 & 0.62 & 0.52 & 0.81 & 0.86 & 0.61 \\
97\% & 0.65 & 0.76 & 0.37 & 0.91 & 0.80 & 0.88 \\
99\% & 0.47 & 0.93 & 0.32 & 0.93 & 0.72 & 0.94 \\

\bottomrule
\end{tabular}
\end{table*}

\begin{table*}[t]
\centering
\caption{Macro F1 of each stack model within its scope, out of fold,
per system.}
\label{tab:system-stages}
\small
\begin{tabular}{lrrrr}
\toprule
System & A & B1 & B2 & C \\
\midrule
Stack without language models & 0.845 & 0.730 & 0.388 & 0.888 \\
Stack with RoBERTa (baseline) & 0.931 & 0.971 & 0.867 & 0.935 \\
Stack with Decider (t4), no RoBERTa & 0.916 & 0.954 & 0.801 & 0.916 \\
Stack with RoBERTa + Decider (t8) & 0.938 & 0.968 & 0.879 & 0.939 \\
Stack with RoBERTa + Decider (t4) & 0.939 & 0.969 & 0.872 & 0.940 \\

\bottomrule
\end{tabular}
\end{table*}

\begin{table}[t]
\centering
\caption{Strands Decider out-of-fold macro F1 by epoch (pooled, and
per held-out fold). Epochs 6--7 continue from epoch 5 with a new
learning-rate schedule peaking at $3\times10^{-5}$.}
\label{tab:epochs}
\begin{tabular}{lrrrr}
\toprule
Epoch & Pooled & Fold 1 & Fold 2 & Fold 3 \\
\midrule
1 & 0.753 & 0.748 & 0.725 & 0.802 \\
2 & 0.794 & 0.768 & 0.801 & 0.814 \\
3 & 0.801 & 0.785 & 0.794 & 0.825 \\
4 & 0.814 & 0.795 & 0.814 & 0.835 \\
\textbf{5} & \textbf{0.822} & 0.804 & 0.824 & 0.840 \\
6 & 0.821 & 0.812 & 0.811 & 0.841 \\
7 & 0.821 & 0.812 & 0.813 & 0.839 \\
\bottomrule
\end{tabular}
\end{table}

\begin{table*}[t]
\centering
\caption{Decider variants as standalone classifiers, out of fold.
Size: the deployed model on disk, base weights included. Agreement:
with the full model's predictions.}
\label{tab:compression}
\begin{tabular}{lrrrr}
\toprule
Variant & Macro F1 & Acc. & Size (GB) & Agree \\
\midrule
full (bf16 + LoRA) & 0.822 & 0.912 & 4.5 & -- \\
8-bit & 0.822 & 0.912 & 2.3 & 99.4\% \\
4-bit & 0.826 & 0.912 & 1.7 & 98.6\% \\
trimmed 8-bit & 0.822 & 0.912 & 1.4 & 99.4\% \\
trimmed 4-bit & 0.826 & 0.912 & 0.76 & 98.6\% \\
\bottomrule
\end{tabular}
\end{table*}

\begin{table}[t]
\centering
\caption{Each model of the deployed stack within its scope, out of
fold.}
\label{tab:stages}
\small\setlength{\tabcolsep}{4pt}
\begin{tabular}{lrr}
\toprule
Model & Accuracy & Macro F1 \\
\midrule
A: group & 0.946 & 0.939 \\
B1: \cls{Teams} or \cls{Logistics} & 0.982 & 0.969 \\
B2: commitment, \cls{No} or \cls{Uncertain} & 0.930 & 0.872 \\
C: \cls{Yes} or \cls{Yes as sub} & 0.942 & 0.940 \\
\midrule
Combined (seven intents) & 0.934 & 0.855 \\

\bottomrule
\end{tabular}
\end{table}

\begin{table*}[t]
\centering
\caption{Confusion matrix of the deployed classifier, out of fold:
annotated intent (rows) against shown intent (columns), in messages.}
\label{tab:confusion}
\small
\begin{tabular}{lw{c}{2.8em}w{c}{2.8em}w{c}{2.8em}w{c}{2.8em}w{c}{2.8em}w{c}{2.8em}w{c}{2.8em}}
\toprule
 & \multicolumn{1}{c}{\makebox[0pt][l]{\hspace{-0.6em}\rotatebox{22.5}{\cls{Yes}}}} & \multicolumn{1}{c}{\makebox[0pt][l]{\hspace{-0.6em}\rotatebox{22.5}{\cls{Yes as sub}}}} & \multicolumn{1}{c}{\makebox[0pt][l]{\hspace{-0.6em}\rotatebox{22.5}{\cls{No}}}} & \multicolumn{1}{c}{\makebox[0pt][l]{\hspace{-0.6em}\rotatebox{22.5}{\cls{Uncertain}}}} & \multicolumn{1}{c}{\makebox[0pt][l]{\hspace{-0.6em}\rotatebox{22.5}{\cls{Teams}}}} & \multicolumn{1}{c}{\makebox[0pt][l]{\hspace{-0.6em}\rotatebox{22.5}{\cls{Logistics}}}} & \multicolumn{1}{c}{\makebox[0pt][l]{\hspace{-0.6em}\rotatebox{22.5}{\cls{Banter}}}} \\

\midrule
\cls{Yes} & \textbf{415} & 24 & 7 & 6 & 0 & 14 & 7 \\
\cls{Yes as sub} & 12 & \textbf{279} & 7 & 10 & 1 & 13 & 0 \\
\cls{No} & 10 & 2 & \textbf{711} & 15 & 1 & 23 & 14 \\
\cls{Uncertain} & 10 & 16 & 15 & \textbf{98} & 0 & 12 & 2 \\
\cls{Teams} & 4 & 3 & 0 & 0 & \textbf{1008} & 32 & 62 \\
\cls{Logistics} & 40 & 20 & 39 & 18 & 51 & \textbf{4684} & 222 \\
\cls{Banter} & 16 & 2 & 18 & 12 & 89 & 330 & \textbf{9395} \\

\bottomrule
\end{tabular}
\end{table*}

\begin{table*}[t]
\centering
\caption{Confusion matrices of the four models of the deployed stack,
each over the messages in its scope, out of fold: annotated (rows)
against shown (columns), in messages.}
\label{tab:confusion-stages}
\small
\begin{minipage}[t]{0.49\textwidth}
\centering
Model A\par\smallskip
\begin{tabular}{lw{c}{2.8em}w{c}{2.8em}w{c}{2.8em}}
\toprule
 & \multicolumn{1}{c}{\makebox[0pt][l]{\hspace{-0.6em}\rotatebox{22.5}{\cls{RSVP}}}} & \multicolumn{1}{c}{\makebox[0pt][l]{\hspace{-0.6em}\rotatebox{22.5}{\cls{Logistics or teams}}}} & \multicolumn{1}{c}{\makebox[0pt][l]{\hspace{-0.6em}\rotatebox{22.5}{\cls{Banter}}}} \\

\midrule
\cls{RSVP} & \textbf{1637} & 64 & 23 \\
\cls{Logistics or teams} & 124 & \textbf{5775} & 284 \\
\cls{Banter} & 48 & 419 & \textbf{9395} \\

\bottomrule
\end{tabular}
\end{minipage}\hfill
\begin{minipage}[t]{0.49\textwidth}
\centering
Model B1\par\smallskip
\begin{tabular}{lw{c}{2.8em}w{c}{2.8em}}
\toprule
 & \multicolumn{1}{c}{\makebox[0pt][l]{\hspace{-0.6em}\rotatebox{22.5}{\cls{Teams}}}} & \multicolumn{1}{c}{\makebox[0pt][l]{\hspace{-0.6em}\rotatebox{22.5}{\cls{Logistics}}}} \\

\midrule
\cls{Teams} & \textbf{1059} & 50 \\
\cls{Logistics} & 64 & \textbf{5010} \\

\bottomrule
\end{tabular}
\end{minipage}

\bigskip
\begin{minipage}[t]{0.49\textwidth}
\centering
Model B2\par\smallskip
\begin{tabular}{lw{c}{2.8em}w{c}{2.8em}w{c}{2.8em}}
\toprule
 & \multicolumn{1}{c}{\makebox[0pt][l]{\hspace{-0.6em}\rotatebox{22.5}{\cls{Yes or yes as sub}}}} & \multicolumn{1}{c}{\makebox[0pt][l]{\hspace{-0.6em}\rotatebox{22.5}{\cls{No}}}} & \multicolumn{1}{c}{\makebox[0pt][l]{\hspace{-0.6em}\rotatebox{22.5}{\cls{Uncertain}}}} \\

\midrule
\cls{Yes or yes as sub} & \textbf{766} & 16 & 13 \\
\cls{No} & 22 & \textbf{735} & 19 \\
\cls{Uncertain} & 31 & 19 & \textbf{103} \\

\bottomrule
\end{tabular}
\end{minipage}\hfill
\begin{minipage}[t]{0.49\textwidth}
\centering
Model C\par\smallskip
\begin{tabular}{lw{c}{2.8em}w{c}{2.8em}}
\toprule
 & \multicolumn{1}{c}{\makebox[0pt][l]{\hspace{-0.6em}\rotatebox{22.5}{\cls{Yes}}}} & \multicolumn{1}{c}{\makebox[0pt][l]{\hspace{-0.6em}\rotatebox{22.5}{\cls{Yes as sub}}}} \\

\midrule
\cls{Yes} & \textbf{446} & 27 \\
\cls{Yes as sub} & 19 & \textbf{303} \\

\bottomrule
\end{tabular}
\end{minipage}
\end{table*}

\section{Choosing the threshold in practice}
\label{app:times}

\paragraph{The optimal precision.} The policy of
Section~\ref{sec:design} is stated as a required precision per
intent. The precision to require is the one the classifier achieves at
the optimal threshold, $P_c^{*} = P_c(\tau^{*})$, read off the intent's
precision-recall curve. It is always above $\tau^{*}$, because the
messages above the threshold are on average more confident than those
at it, and it differs between intents, because their curves differ. In
practice the procedure is:
\begin{enumerate}
  \item log, for written RSVPs handled by hand, the time from opening
    each to completing it, and average to obtain $\hat t_m$;
  \item log, for wrong automatic changes, the time spent noticing
    and undoing each, and average to obtain $\hat t_c$;
  \item set $\hat\tau^{*} = \hat t_c / (\hat t_m + \hat t_c)$;
  \item for each intent, read the precision $P_c(\hat\tau^{*})$ off its
    out-of-fold curve and use it as that intent's required precision.
\end{enumerate}

\paragraph{Measured times.} Both times depend on the admin: their
familiarity with the tools and fallbacks, their schedule (at work, on
holiday, in another time zone), their connectivity (driving, flying,
in a cinema) and the devices to hand. At a desk, logged in to the
group's sign-up system as an admin, acting on an RSVP takes about a
minute and correcting a wrong change about two. That is rarely the
situation: players often withdraw or offer to sub while the admin is
driving to the game, and changes announced only in the chat are often
entered after the game, when much of the sign-up list must be put
right. In our group, the median delay from a written RSVP to its
manual action was 17 minutes, and from a wrong change to its
correction 26 minutes.

Research on interruptions explains delays of this length: switching
tasks has a cost of its own~\citep{monsell2003task}, and interrupted
work is often resumed only after many minutes and other
tasks~\citep{mark2005fragmented,iqbal2007disruption}. It also shows
why the at-desk times understate the cost. An admin loses not only
the minute an action takes but the switch into and out of it, which
cuts into whatever they were doing, paid work or family time alike:
attention lingers on the interrupting task and impairs the next
one~\citep{leroy2009attention}, and interrupted people make up for it
by working faster under more stress~\citep{mark2008interrupted}.
Section~\ref{sec:time} therefore takes the observed delays as the
times.

\section{Deriving the optimal threshold}
\label{app:derivation}

Table~\ref{tab:symbols} lists the symbols of Section~\ref{sec:time}.
Because confidence is calibrated (Section~\ref{sec:stack}), a message
shown as $c$ with confidence $s$ is right with probability $s$, and
Equation~\eqref{eq:saving} can be written as a sum over the automated
messages, with $n_c(s)$ the density of messages shown as $c$ at
confidence $s$:
\begin{equation}
  S_c(\tau) = \int_{\tau}^{1}
    \bigl[s\,t_m - (1-s)\,t_c\bigr]\,n_c(s)\,ds .
  \label{eq:integral}
\end{equation}
Differentiating with respect to the lower limit,
\begin{equation}
  \frac{dS_c}{d\tau} = -\bigl[\tau\,t_m - (1-\tau)\,t_c\bigr]\,
    n_c(\tau),
  \label{eq:derivative}
\end{equation}
which is positive below and negative above $\tau^{*} = t_c/(t_m +
t_c)$ (Equation~\eqref{eq:threshold}), so $S_c$ is largest there.

\begin{table*}[t]
\centering
\caption{Symbols of the time-saving analysis.}
\label{tab:symbols}
\small
\begin{tabular}{lp{11cm}}
\toprule
Symbol & Meaning \\
\midrule
$c$ & An acted-on intent: \cls{Yes}, \cls{Yes as sub} or \cls{No}. \\
$s$ & A message's calibrated confidence in its shown intent: the
  estimated probability that the intent is right. \\
$\tau$ & The confidence threshold: a message shown as $c$ is acted on
  automatically when $s \geq \tau$. \\
$N_c$ & The number of messages whose true intent is $c$. \\
$R_c(\tau)$ & Recall of $c$ at threshold $\tau$: the share of the
  $N_c$ messages that are shown as $c$ with $s \geq \tau$. \\
$P_c(\tau)$ & Precision of $c$ at threshold $\tau$: the share of
  messages shown as $c$ with $s \geq \tau$ whose true intent is $c$. \\
$n_c(s)$ & The density of messages shown as $c$ at confidence $s$. \\
$t_m$ & Mean time an admin loses handling a written RSVP by hand:
  reading it, deciding, changing the sign-up list, and the
  interruption this causes. \\
$t_c$ & Mean time an admin loses to a wrong automatic change:
  noticing it and undoing it. Any handling the message needs is the
  same as without automation. \\
$S_c(\tau)$ & Expected time saved by acting on $c$ automatically at
  threshold $\tau$, against handling every message by hand. \\
$\tau^{*}$ & The threshold that maximises $S_c(\tau)$. \\
$P_c^{*}$ & The precision to require of $c$: $P_c(\tau^{*})$. \\
\bottomrule
\end{tabular}
\end{table*}

\section{Where the admin's time goes}
\label{app:automation}

Table~\ref{tab:automation} applies the optimal threshold
$\tau^{*} = 0.605$ to
every training message, out of fold. Unlike Table~\ref{tab:confusion},
it has an eighth column, \cls{None}: messages shown as an acted-on
intent with confidence below $\tau^{*}$, which the bot leaves to the
admin. Each cell is shaded by the admin time its messages account
for, at $t_m = \num{1020}$~s and
$t_c = \num{1560}$~s.

Green cells are right automatic changes, each saving $t_m$: together
347.6~h. Red cells
are time the admin still spends, of two kinds. A wrong automatic
change (an acted-on column off the diagonal) costs $t_c$ to undo, and
when the message is in fact another acted-on intent, $t_m$ more to
handle it by hand: together
30.8~h of
corrections. An acted-on RSVP that the bot does not act on, because
it falls below the threshold (\cls{None}) or is shown as an intent
that is not acted on, is handled by hand for $t_m$, as is the
misread RSVP of a wrong change: together
97.5~h. Unshaded
cells cost nothing: messages that need no action and receive none.

Handling every RSVP by hand would take
445.1~h, the
green and the manual red together. The manual red is spent with or
without automation, so the saving of Equation~\eqref{eq:saving},
summed over the acted-on intents, is the green less the corrections:
316.9~h.

\begin{table*}[t]
\centering
\caption{Admin time at the optimal threshold, out of fold: annotated
intent (rows) against shown intent (columns), in messages.
\cls{None}: shown as an acted-on intent below the threshold, so left
to the admin. Green: time saved by right automatic changes. Red: time
the admin still spends, undoing wrong changes or handling missed
RSVPs by hand. Shades grow with the square root of the cell's total
time; unshaded cells cost nothing.}
\label{tab:automation}
\small
\begin{tabular}{lw{c}{2.8em}w{c}{2.8em}w{c}{2.8em}w{c}{2.8em}w{c}{2.8em}w{c}{2.8em}w{c}{2.8em}w{c}{2.8em}}
\toprule
 & \multicolumn{1}{c}{\makebox[0pt][l]{\hspace{-0.6em}\rotatebox{22.5}{\cls{Yes}}}} & \multicolumn{1}{c}{\makebox[0pt][l]{\hspace{-0.6em}\rotatebox{22.5}{\cls{Yes as sub}}}} & \multicolumn{1}{c}{\makebox[0pt][l]{\hspace{-0.6em}\rotatebox{22.5}{\cls{No}}}} & \multicolumn{1}{c}{\makebox[0pt][l]{\hspace{-0.6em}\rotatebox{22.5}{\cls{Uncertain}}}} & \multicolumn{1}{c}{\makebox[0pt][l]{\hspace{-0.6em}\rotatebox{22.5}{\cls{Teams}}}} & \multicolumn{1}{c}{\makebox[0pt][l]{\hspace{-0.6em}\rotatebox{22.5}{\cls{Logistics}}}} & \multicolumn{1}{c}{\makebox[0pt][l]{\hspace{-0.6em}\rotatebox{22.5}{\cls{Banter}}}} & \multicolumn{1}{c}{\makebox[0pt][l]{\hspace{-0.6em}\rotatebox{22.5}{\cls{None}}}} \\

\midrule
\cls{Yes} & \cellcolor{timesaved!45}\textbf{339} & \cellcolor{timelost!18}10 & \cellcolor{timelost!13}2 & \cellcolor{timelost!13}6 & 0 & \cellcolor{timelost!16}14 & \cellcolor{timelost!13}7 & \cellcolor{timelost!28}95 \\
\cls{Yes as sub} & \cellcolor{timelost!13}2 & \cellcolor{timesaved!38}\textbf{221} & \cellcolor{timelost!14}4 & \cellcolor{timelost!14}10 & \cellcolor{timelost!10}1 & \cellcolor{timelost!15}13 & 0 & \cellcolor{timelost!25}71 \\
\cls{No} & \cellcolor{timelost!13}2 & 0 & \cellcolor{timesaved!60}\textbf{667} & \cellcolor{timelost!16}15 & \cellcolor{timelost!10}1 & \cellcolor{timelost!18}23 & \cellcolor{timelost!16}14 & \cellcolor{timelost!23}54 \\
\cls{Uncertain} & \cellcolor{timelost!14}5 & \cellcolor{timelost!12}2 & \cellcolor{timelost!14}6 & \textbf{98} & 0 & 12 & 2 & 28 \\
\cls{Teams} & \cellcolor{timelost!10}1 & 0 & 0 & 0 & \textbf{1008} & 32 & 62 & 6 \\
\cls{Logistics} & \cellcolor{timelost!15}8 & \cellcolor{timelost!14}5 & \cellcolor{timelost!17}14 & 18 & 51 & \textbf{4684} & 222 & 72 \\
\cls{Banter} & 0 & \cellcolor{timelost!10}1 & \cellcolor{timelost!15}9 & 12 & 89 & 330 & \textbf{9395} & 26 \\

\bottomrule
\end{tabular}
\end{table*}

\section{The application in detail}
\label{app:application}

\paragraph{From intent to ledger entry.} Live, each new message of an
open conversation is scored with the stack. The language models
score it from live context, the other features are built as in
training, and the {\it message intent sequences} features use the
intents already predicted. An intent mapped to an RSVP, with
certainty permitting full automation, then becomes a
ledger entry for the sender and the conversation's game:
\begin{itemize}
  \item \cls{Yes} appends a sign-up;
  \item \cls{Yes as sub} appends a sign-up as a substitute;
  \item \cls{No} appends a cancellation of the sender's active
    sign-up, or no action at all if they weren't signed up;
  \item \cls{Uncertain}, \cls{Teams}, \cls{Logistics} and
    \cls{Banter} append nothing.
\end{itemize}
No entry is made for a game that has closed, and none for a change
that would have no effect (a \cls{Yes} from a player already signed
up, or a \cls{No} from one who is not). The player then receives a
private message confirming the change, which ends:
\begin{chat}
If this was a mistake, please update your RSVP via [link]
\end{chat}
Following the link and changing the RSVP appends a compensating
entry. Teams are rebalanced, and the change is shown at once to anyone
viewing the game lineup.

\paragraph{A chatbot for uncertain messages.} Messages in the
follow-up tiers are handled by a simple chatbot, which
writes to people directly rather than in the group. Its messages are
generated from fixed templates, so its wording is predictable. Suppose
a player writes ``Yeah should be grand'' and the classifier reads it
as \cls{Yes} with confidence in the follow-up tier. The chatbot messages
the player:
\begin{chat}
Hi Ciarán, you wrote in [group]:
\quoted{Yeah should be grand}
Can you confirm if you will be playing or not?\\
(automated message)
\end{chat}
The response is classified with the same classifier, standing in for
the original message in the original conversation, so ``yep'' or
``can't now, sorry'' is read in context. If the answer alone is not
an RSVP, it is tried once more appended to the original message. If
the result is an RSVP, the corresponding ledger entry is made:
\begin{chat}
Thanks Ciarán, I've noted that you're playing.\\
(automated message)
\end{chat}
Otherwise the chatbot hands the question to an administrator:
\begin{chat}
I'll ask an admin to help with this.\\
(automated message)
\end{chat}
Messages in the lowest tier go to an administrator:
\begin{chat}
Hi Aoife, Ciarán Doe wrote in [group]:
\quoted{Might chance it if the knee holds up}
Can you confirm if Ciarán will be playing or not?\\
(automated message)
\end{chat}
The administrator's answer refers to the player in the third person
(``he is, yeah''), so a small local language model first rewrites it
in the first person (``I am, yeah'') before it is classified, keeping
the classifier's input in the form it was trained on. Each person has
at most one open clarification at a time, and others wait their turn.
A clarification is closed without effect if the player posts a newer
RSVP in the group, or if the game closes.

\section{Further lessons and future work}
\label{app:lessons}

\subsection{Lessons learned}

\paragraph{Errors in the annotation, not the model.} Many of the
classifier's apparent errors were annotation mistakes
(Appendix~\ref{app:annotation}). Bulk acceptance of confident predictions
saves annotation time but feeds the classifier's own mistakes back
into its training data; a work list that brings
the most confidently wrong labels to the top helps annotators
balance between automation and rigour.

\paragraph{The label set is found, not given.} Intents that seemed
distinct at the start proved hard to separate in practice, and were
merged (an early \cls{Cancel} into \cls{No}).

\paragraph{Exports are not the live chat.} The chat export lacks
stable sender identifiers, attributable poll votes and media types
that match what the live bridge delivers (Section~\ref{sec:data}).
Training data from an export must be reconciled with the live feed,
or features differ between training and deployment.

\paragraph{Precision targets are arbitrary.} A fixed precision bar,
such as the 97\% we began with, leaves many correct RSVPs to be
handled by hand. Section~\ref{sec:time} replaces it with the threshold
at which automation stops saving time; the deployed 95\% bar rests on
times measured in one group, and other groups and admins may warrant
another.

\paragraph{In deployment.} Once the feature was announced, only about
half of the group went back to RSVPing in writing; the rest kept using
the sign-up link in each game's invitation. Reading the chat is
therefore most valuable as an on-ramp that removes the onboarding
barrier, while players settle into the standard route over time. We
suggest keeping a low-cost sign-up page rather than total
replacement with a costlier NLP system: low cost justifies
steering players towards it, and the classifier catches RSVP
changes that bypass it.

\subsection{Future work}
\label{sec:future}

This paper establishes the task, the system and its first
classifier on the group for which it was built. Several directions
were deliberately left out of scope for this first study and are the
subject of work in progress.

\paragraph{Beyond one group.} The data come from a single Dublin
group, annotated by one person who knows its members and its idiom.
The obvious next step is to apply the annotation tool to further
groups, in Ireland and elsewhere, both to test how well the classifier
transfers between groups and dialects and to measure agreement between
annotators. A larger corpus will also tighten the intervals on the
gains reported here, several of which are suggestive rather than
conclusive.

\paragraph{Measuring time.} The times of Section~\ref{sec:time}
are the median delays observed in the group, a proxy for the time
lost. Logging each manual action and correction would
measure them directly, and would allow a
threshold per admin or per situation, such as the hour before
kick-off.

\paragraph{More feature sources.} Linking senders to players
(Section~\ref{sec:data}) already gives the classifier features from
the player database: age, reliability, availability and
organisational activity (Section~\ref{sec:nonling}). The
same link makes further sources of information about players
available as features, beyond what the chat itself records; these
are expected to help most for the players whose writing says least.

\paragraph{Refinements to the evaluation.} Three refinements would
make the out-of-fold estimates still closer to live performance.
Training the language models and the stack on identical folds would
remove a second-order dependence between them. Feeding the
previous-class features predicted rather than annotated intents
during cross-validation would reproduce the live setting exactly.
And selecting the Decider's training epoch on a separate split would
remove the small optimism of choosing it by the score that is
reported.

\end{document}